\documentclass[10pt,twocolumn,letterpaper]{article}
\newcommand{\ours}{DIAN-KD}
\usepackage{comment}
\usepackage{multirow}
 \usepackage{wacv}              

\definecolor{wacvblue}{rgb}{0.21,0.49,0.74}
\usepackage[pagebackref,breaklinks,colorlinks,allcolors=wacvblue]{hyperref}

\def\wacvPaperID{1065} 
\def\confName{WACV}
\def\confYear{2027}

\title{Directional Anchored Knowledge Distillation: Decoupling Input Difficulty from Target Reliability}

\author{Yazeed Alharbi \quad Asma Ibrahim \quad Daulet Toibazar \\ \quad Fahad Alotaibi \quad Haneen Alhomoud \quad Pedro Mengibar \quad Murtadha Aljubran\\
HUMAIN\\
{\tt\small yaharbi@humain.com}}

\usepackage{stfloats}
\begin{document}

\maketitle

\begin{abstract}
Standard knowledge distillation evaluates the student and teacher on the same input view, coupling how difficult that input is for the student with how reliable the teacher's target is on it. On perturbed or hard inputs, the teacher's own prediction can be unstable, and the student inherits that instability along with the supervision. We propose DIrectional ANchored Knowledge Distillation (\ours), which decouples these two factors by training the student on a challenging view of an input while anchoring part of its supervision to the teacher's prediction on a cleaner view of the same input. \ours{} combines matched and anchored supervision across two transformation families, augmentation and interpolation, which we show play complementary roles: anchoring augmented views, which perturb the input while preserving class identity, recovers teacher errors, while interpolated views, which can alter semantic content itself, contribute primarily to preserving teacher-correct behavior rather than error recovery. We further show the augmentation-anchoring benefit is strictly directional. Assigning the hard view to the student and the clean view to the teacher drives the gain, while reversing this assignment eliminates it entirely. To characterize these effects, we introduce a preservation-rescue decomposition that splits student accuracy on examples the teacher classifies correctly from examples it misclassifies. Under this decomposition, existing KD methods, including recent cross-view approaches, improve aggregate accuracy almost entirely through preservation, leaving rescue largely unaddressed and at times moving opposite to what aggregate accuracy suggests, while \ours{} improves rescue substantially without sacrificing preservation. Across same-architecture and cross-architecture CIFAR-100 benchmarks, \ours{} achieves the best top-1 accuracy on 7 of 9 settings and remains competitive with recent methods on ImageNet.

\end{abstract}

\begin{figure}
  \centering
  \includegraphics[width=0.45\textwidth]{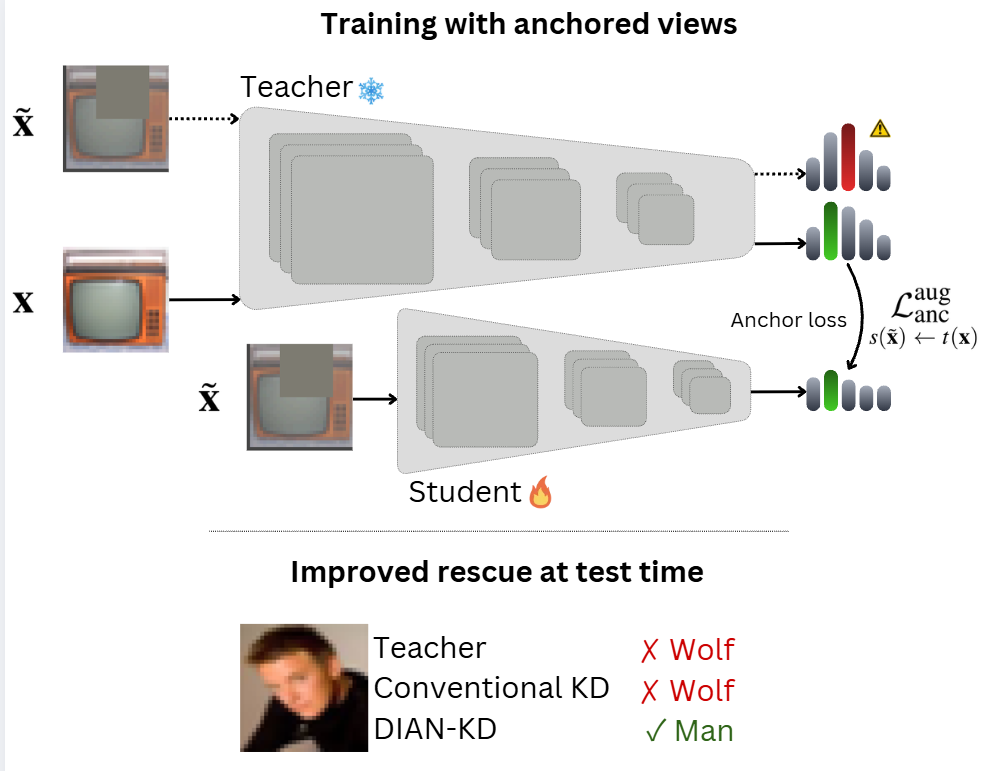}
  \caption{Illustration of the anchored augmentation branch in \ours{}. Same-view distillation may transfer unstable teacher predictions on augmented inputs, whereas anchored supervision trains the student on the augmented view but uses the clean-view teacher target, \(\mathcal{L}^{\mathrm{aug}}_{\mathrm{anc}}: s(\tilde{\mathbf{x}}) \leftarrow t(\mathbf{x})\). In the full objective, this anchored term is combined with matched-view supervision to balance rescue and preservation.}
  \label{fig:teaser}
\end{figure}

\section{Introduction}
\label{sec:intro}
 
While modern AI systems continue to scale in both size and capability, their cost
of training and deployment renders them impractical in many scenarios.
Applications with memory, latency, or energy constraints often require compact
models, creating a gap between frontier model capability and deployable model
capability. Knowledge distillation (KD) addresses this gap by training a smaller
student model to match the outputs of a larger teacher \cite{kd}. Compared with
training on hard labels alone, distillation provides richer supervision through
the teacher's predictive distribution, which encodes relationships among classes
that one-hot labels discard.

However, standard KD evaluates the student and teacher on the same input view,
which couple how difficult that input is
for the student, and how reliable the teacher's target is on it. On clean inputs the teacher is usually both confident and
correct. But on perturbed or difficult inputs, the coupling becomes a
liability. The teacher's prediction can become unstable under the same
transformation the student is being asked to learn from, and same-view
supervision passes that instability directly to the student. Difficulty and
reliability are treated as a single axis when they are, in fact, separable.

We address this with directional anchoring where we train the student on a more difficult view while computing the teacher's target from a cleaner view of the same input, as illustrated in Figure 1. This decouples input difficulty from target reliability. The difficult student view exposes failure modes, while the clean teacher view keeps the supervisory signal stable. We instantiate this as \ours{}, an objective that combines anchored and matched-view terms across two transformation families, augmentation and interpolation, derived from a two-axis design space over student and teacher views  (Section~\ref{sec:method}). We show the resulting gain is strictly directional and that augmentation and interpolation play complementary roles  (Section~\ref{sec:exps}).

To characterize why this design succeeds where uniform imitation does not, we introduce a preservation-rescue decomposition, applied for analysis rather than a training signal. Preservation measures student performance on examples the teacher classifies correctly, while rescue measures performance on examples it misclassifies. This decomposition offers a finer-grained view of the capacity gap between teacher and student \cite{takd,zhu2021student}. We explore how a fixed-capacity student allocates capacity between preserving reliable teacher behavior and recovering from teacher failures. Applying it to existing methods, we find that most improvements are driven almost entirely by preservation, leaving rescue incidental.

Across same-architecture and cross-architecture distillation benchmarks, \ours{}
consistently improves rescue over strong KD baselines and often improves
aggregate accuracy as well. These gains
suggest that a fixed-capacity student's accuracy need not come from imitating
the teacher more precicely, but from reallocating supervision toward the errors
standard imitation objectives leave under-optimized.\newline
Our contributions are:

\begin{itemize}
    \item We identify that same-view supervision in standard KD couples input
    difficulty with target reliability, and propose directional anchoring. The student is trained on a challenging view while anchoring its target to
    the teacher's clean-view prediction. We show the
    resulting gain in rescue is strictly directional, not a generic effect of cross-view
    mismatch.

    \item We formulate a two-axis view design space, organizing matched and
    anchored terms by student and teacher input view across two transformation
    families, and use it to derive \ours's full training objective. We show
    augmentation and interpolation play complementary roles. Anchoring recovers
    teacher errors under augmentation but not under interpolation.

    \item We introduce a preservation-rescue decomposition for analysis that separates student performance on teacher-correct
    and teacher-incorrect examples. We use it to show that rescue occurs
    incidentally in standard KD and recent cross-view methods, while \ours{}
    improves it.

    \item We demonstrate consistent improvements across CIFAR-100
    \cite{cifar100} and ImageNet \cite{imagenet} benchmarks, outperforming
    strong KD \cite{kd,lskd} and recent cross-view baselines \cite{crld,vrm}
    without architectural modifications.
\end{itemize}

\section{Related Work}

\paragraph{Knowledge distillation objectives.}
Knowledge distillation (KD) transfers information from a high-capacity teacher to a smaller student, most commonly through logit-based, feature-based, or relation-based supervision. Classical logit-based KD trains the student to match the teacher's softened output distribution \citep{kd}, while feature-based methods align intermediate representations \citep{fitnets} and relation-based methods preserve pairwise or structural relations among examples \citep{rkd,spkd}. Since our method operates directly on teacher predictions, it is most closely related to logit-based distillation. Recent work has revisited the design of logit losses, showing that alternatives such as MSE on raw logits can outperform KL divergence in some settings \citep{kim2021comparing}, that target-class and non-target-class knowledge play distinct roles \citep{dkd}, and that standard temperature scaling can entangle relative class information with logit-scale matching \citep{lskd}.\newline
\textbf{Capacity gap in teacher-student distillation.}
A recurring explanation for the limits of KD is the capacity gap between teacher and student. Prior work addresses this gap by making the teacher signal easier for the student to absorb, for example through intermediate teacher assistants \citep{takd} or student-customized transfer based on teacher-student compatibility \citep{zhu2021student}. These methods treat the capacity gap primarily as a limitation on how much teacher knowledge can be transferred. In contrast, we argue that student capacity is also an allocation problem. A fixed-capacity student must decide not only how much teacher behavior to imitate, but which teacher behavior should be preserved and which should be corrected.\newline
\textbf{Data augmentation and surrogate data for distillation.}
Another line of work studies KD from the input side by modifying the data used to query the teacher. Mixup-based approaches encourage the student to match teacher behavior on interpolations between examples \citep{zhang2018mixup,yang2022mixskd}, and empirical studies have analyzed when mixup is compatible with KD \citep{choi2023understanding}. More generally, several works show that data augmentation can substantially improve distillation, and study what kinds of augmentations are most useful \citep{li2022role}. HARD generates difficult augmented examples on which the teacher and student disagree, improving robustness and out-of-distribution transfer \citep{nix2023hard}. Recent work further shows that the original training data is not always necessary. A wide range of surrogate datasets, including unnatural synthetic imagery, can be effective for distillation \citep{whatmakes}. These results show that what the teacher is asked to label can strongly affect the knowledge transferred to the student.\newline
\textbf{Teacher errors and rescue behavior.}
Close to our work, recent studies question the assumption that the teacher should always be imitated. Prior analyses show that distillation does not simply produce a faithful clone of the teacher and that different kinds of knowledge may transfer unevenly \citep{stanton2021does,ojha2023what}. Teacher-bias rectification methods further observe that teachers can transmit both correct and incorrect knowledge to students, and propose mechanisms to separate or rectify biased teacher predictions \citep{zhang2025can}. However, these approaches primarily focus on teacher errors visible on the original training set. In high-accuracy regimes, such errors may be extremely sparse, making rescue behavior difficult to measure or optimize.\newline
\textbf{View-mismatched supervision beyond supervised KD.}
Related ideas appear in consistency learning, semi-supervised learning, robustness, and self-supervised distillation training. Several Semi-supervised methods train models to produce consistent predictions across clean, weakly augmented, or strongly augmented views \citep{noisystudent,xie2020uda,sohn2020fixmatch,tarvainen2017mean}. Soft Teacher similarly produces pseudo-labels from a weakly augmented teacher view and trains the student on a strongly augmented counterpart in semi-supervised object detection \citep{xu2021softteacher}. In robustness-oriented KD, AGKD-BML transfers attention knowledge from a clean teacher to a student trained on adversarially perturbed inputs \citep{wang2021agkdbml}. Self-supervised teacher-student methods also use asymmetric views. For example, DINO uses global teacher crops to supervise student predictions over global and local crops \citep{caron2021dino}, while iBOT uses an online teacher tokenizer to supervise masked student views \citep{zhou2022ibot}. These works establish that mismatched views can provide powerful supervision, but their primary goals are consistency, pseudo-labeling, robustness, or representation learning rather than analyzing how KD trades off preserving teacher-correct behavior against recovering teacher errors.\newline
\textbf{Cross-view KD for supervised compression.}
Closer to our setting, supervised distillation methods have incorporated transformed or cross-view teacher--student signals. SSKD augments KD with self-supervised signals from transformed examples \citep{xu2020sskd}, SEED transfers self-supervised similarity distributions from a large teacher to a smaller student \citep{fang2021seed}, and HSAKD uses hierarchical self-supervised augmented distributions as additional distillation targets \citep{yang2021hsakd}. Most directly, CRLD constructs weak and strong views and applies both within-view and cross-view logit distillation to improve KD under overconfident or unreliable teacher predictions \citep{crld}. These methods are important precedents, and our contribution is not the first use of mismatched teacher-student views. Instead, we use the student-view/teacher-view design space to separate matched terms, which provide same-view teacher matching, from anchored terms, which leave the teacher distribution intact but compute it from a cleaner view than the student input. This lets us analyze view asymmetry through preservation and rescue rather than through aggregate accuracy or consistency alone. \newline
\textbf{Our distinction.} A common thread across this prior work is the
assumption that view mismatch between student and teacher is a generically
useful signal, whether for consistency \cite{sohn2020fixmatch,tarvainen2017mean,xie2020uda,noisystudent},
robustness \cite{wang2021agkdbml}, representation learning \cite{caron2021dino,zhou2022ibot}, or
cross-view logit supervision \cite{crld}. We show this assumption is
conditional rather than general. Not every mismatched view helps, and some
configurations actively work against the student. Mismatched interpolation
provides little to no rescue benefit, and matched-view supervision on hard
inputs measurably reduces rescue even as it improves preservation
(Table~\ref{tab:mismatch_rescue}). This isolates the effect from
cross-view mismatch itself. What matters is which network receives the harder
view and which receives the more reliable one, not merely that the two views
differ. We further
show this conditionality is structured, not incidental, through the two-axis
view design space introduced in Section~\ref{sec:method}, which separates
the augmentation and interpolation input families from the matched and anchored
alignment types (Section~\ref{sec:method}). 
Closest to our setting, CRLD~\cite{crld} applies cross-view supervision
symmetrically, in both directions, alongside matched-view terms on each side.
Under our decomposition, this symmetric design improves aggregate accuracy but
not rescue beyond LS-KD~\cite{lskd} (Table~\ref{tab:mismatch_rescue}), suggesting
that symmetric cross-view supervision does not by itself isolate the
directional effect we identify. Our contribution is therefore not the use of
mismatched views. but a characterization
of when and why view-mismatch helps. Directional anchoring on augmented views, as
instantiated in \ours{}, achieves targeted rescue gains that symmetric or
interpolation-based mismatch does not.

\section{Method}
\label{sec:method}
\subsection{Motivation: Teacher Instability Under Transformation}
To quantify the problem, we measure teacher prediction stability on the CIFAR-100 test set under the augmentation policy used during distillation. While the teacher achieves high clean-image accuracy, standard augmentation alters its top-1 predicted class on 12–18\% of test samples across several architectures. Crucially, even when the teacher's prediction remains incorrect, the predicted class often shifts, presenting the student with a noisy, view-dependent target rather than a stable one. Same-view distillation forces the student to absorb this variance directly; symmetric cross-view designs compound it by additionally anchoring the student's clean-view prediction to the teacher's augmented-view output. This motivates the core idea behind directional anchoring: decoupling the student's input difficulty from the teacher's target reliability.

\subsection{The Two-Axis Design Space}

We highlight two structural choices for knowledge distillation: the view on which the student is evaluated and the view on which the teacher target is computed. Standard KD couples these choices by matching the student and teacher on the same clean image. Augmentation-based variants often remain view-matched by using the same transformed input with both networks. We propose disentangling these choices such that the student may be trained on a difficult view, while the teacher target is produced from a cleaner, more semantically stable view. This yields a two-axis design space for constructing distillation terms.

\paragraph{Axis A: Student input view \(\mathbf{u}\).}
This is the image view provided to the student. Common choices include the clean image \(\mathbf{x}\), an augmented view \(\tilde{\mathbf{x}}\), RandAug+Cutout in our setup, or a linear mixup image
\[
\bar{\mathbf{x}}
=
\alpha \mathbf{x}
+
(1-\alpha)\mathbf{x}_p,
\]
where \(\mathbf{x}_p\) is a partner image.

\paragraph{Axis B: Teacher target view \(\mathbf{v}\).}
This is the image view provided to the teacher to produce the target distribution. Similar to the student view, it can also be augmented or mixed with other samples.

For any pair of student and teacher views \((\mathbf{u},\mathbf{v})\), we define the temperature-softened distillation term as
\begin{equation}
\operatorname{KD}_{T}
\left(
\mathbf{u}, \mathbf{v}
\right)
\equiv
T^{2}
\cdot
\operatorname{KL}
\left(
q_t(\mathbf{v})
\;\middle\|\;
q_s(\mathbf{u})
\right),
\tag{4}
\end{equation}
where
\[
q_s(\mathbf{u})
=
\sigma
\left(
\frac{\operatorname{LS}(s(\mathbf{u}))}{T}
\right),
\qquad
q_t(\mathbf{v})
=
\sigma
\left(
\frac{\operatorname{LS}(t(\mathbf{v}))}{T}
\right).
\]
Here \(\sigma\) is the softmax, \(T\) is the distillation temperature, and
\[
\operatorname{LS}(\mathbf{z})
=
\frac{\mathbf{z} - \mu(\mathbf{z})}
{\sigma_{\mathrm{std}}(\mathbf{z})}
\]
is the per-sample logit standardization\citep{lskd}, with \(\mu(\mathbf{z})\) and \(\sigma_{\mathrm{std}}(\mathbf{z})\) computed over the class dimension.

Based on the relationship between \(\mathbf{u}\) and \(\mathbf{v}\), we distinguish two types of terms:

\begin{itemize}
    \item \textbf{Matched-view terms} \((\mathbf{u}=\mathbf{v})\): the student input and teacher target are computed from the same view. These terms ask the student to reproduce the teacher's behavior on the same observation.

    \item \textbf{Anchored, or directional view-asymmetric, terms} \((\mathbf{u}\neq\mathbf{v})\): the student observes a perturbed view, while the teacher target is computed from a structurally distinct and typically more stable view, such as the clean image. These terms decouple the difficulty of the student input from the stability of the teacher target. Unlike logit-level correction, which modify the teacher's output distribution, view-level correction leaves the teacher distribution intact and changes only the input view used to compute it.
\end{itemize}


\subsection{Selected Branches and Final Objective}
\label{sec:selected-branches}

Building on the two-axis design space, we propose a four-branch objective containing both matched-view and anchored terms. The branches are organized along two axes: the input family, augmentation or mixup, and the alignment type, matched or anchored. Matched-view terms provide direct teacher-matching supervision on the same input view, while anchored terms train the student on a perturbed view using a clean-view teacher target.

\subsubsection{Anchored Branches}

The first anchored branch uses an augmented student view and a clean teacher view. The augmented view challenges the student, while the clean teacher view provides a semantically anchored target:
\begin{equation}
\mathcal{L}^{\mathrm{aug}}_{\mathrm{anc}}
=
\operatorname{KD}_{T}
\left(
\tilde{\mathbf{x}}, \mathbf{x}
\right).
\tag{5}
\end{equation}

The second anchored branch applies the same view-asymmetric principle to interpolated inputs. We define an anchor-dominant mixup image
\begin{equation}
\bar{\mathbf{x}}_{a}
=
\alpha_{a}\mathbf{x}
+
(1-\alpha_{a})\mathbf{x}_{p},
\qquad
\alpha_{a}
\sim
\mathcal{U}(a_{a}, b_{a}),
\tag{6}
\end{equation}
and compute the teacher target from the clean anchor image:
\begin{equation}
\mathcal{L}^{\mathrm{mix}}_{\mathrm{anc}}
=
\operatorname{KD}_{T}
\left(
\bar{\mathbf{x}}_{a}, \mathbf{x}
\right).
\tag{7}
\end{equation}

\subsubsection{Matched-View Branches}

The first matched-view branch applies both the student and teacher to the augmented image:
\begin{equation}
\mathcal{L}^{\mathrm{aug}}_{\mathrm{mat}}
=
\operatorname{KD}_{T}
\left(
\tilde{\mathbf{x}}, \tilde{\mathbf{x}}
\right).
\tag{8}
\end{equation}
This provides matched-view supervision on transformed inputs.

The second matched-view branch uses a partner-dominant mixup image. We define
\begin{equation}
\bar{\mathbf{x}}_{m}
=
\alpha_{m}\mathbf{x}
+
(1-\alpha_{m})\mathbf{x}_{p},
\qquad
\alpha_{m}
\sim
\mathcal{U}(a_{m}, b_{m}),
\tag{9}
\end{equation}
and apply both networks to the same mixed image:
\begin{equation}
\mathcal{L}^{\mathrm{mix}}_{\mathrm{mat}}
=
\operatorname{KD}_{T}
\left(
\bar{\mathbf{x}}_{m}, \bar{\mathbf{x}}_{m}
\right).
\tag{10}
\end{equation}

\subsubsection{Combined Objective}

A ground-truth cross-entropy term on the augmented view provides label-level supervision:
\begin{equation}
\mathcal{L}_{\mathrm{CE}}
=
\operatorname{CrossEntropy}
\left(
s(\tilde{\mathbf{x}}), y
\right).
\tag{11}
\end{equation}

The total loss is a weighted sum:
\begin{equation}
\boxed{
\begin{aligned}
\mathcal{L}
=
&\;
\lambda_{\mathrm{CE}}\mathcal{L}_{\mathrm{CE}}
+
\lambda^{\mathrm{aug}}_{\mathrm{anc}}
\mathcal{L}^{\mathrm{aug}}_{\mathrm{anc}}
+
\lambda^{\mathrm{mix}}_{\mathrm{anc}}
\mathcal{L}^{\mathrm{mix}}_{\mathrm{anc}}
\\
&\quad
+
\lambda^{\mathrm{aug}}_{\mathrm{mat}}
\mathcal{L}^{\mathrm{aug}}_{\mathrm{mat}}
+
\lambda^{\mathrm{mix}}_{\mathrm{mat}}
\mathcal{L}^{\mathrm{mix}}_{\mathrm{mat}} .
\end{aligned}
}
\tag{12}
\end{equation}

Matched and anchored losses do not provide conflicting supervision. The augmentation-based branches give the clearest example. Both \(\mathcal{L}^{\mathrm{aug}}_{\mathrm{mat}}\) and \(\mathcal{L}^{\mathrm{aug}}_{\mathrm{anc}}\) supervise the same student prediction \(s(\tilde{\mathbf{x}})\), but use different teacher targets, \(t(\tilde{\mathbf{x}})\) and \(t(\mathbf{x})\), respectively. For the teacher-to-student KL direction, a weighted sum of two such terms is equivalent, up to a student-independent constant, to distillation from the weighted average teacher target. Thus, when two loss terms share the same student view, the anchored branch can be interpreted as a soft correction of the matched teacher target rather than as conflicting supervision. The relative weighting controls the balance between same-view teacher matching and clean-anchored supervision. The full derivation and the discussion of cases with different student views are provided in the supplementary material.

The temperature \(T\), loss weights \(\lambda_{*}\), augmentation policy, mixup intervals, and optimization details are hyperparameters; the values used in our experiments are reported in the supplementary material.

\section{Experiments}
\label{sec:exps}

We follow the standard benchmarks for knowledge distillation. We evaluate our method in comparison with other distillation methods on CIFAR-100\citep{cifar100} and ImageNet\citep{imagenet}. 
Furthermore, we qualitatively demonstrate the gains in rescue in comparison with other methods. Finally, we perform ablation studies to gauge the impact of matched and mismatched views on preservation and rescue.\newline
\textbf{Setting} We follow the standard CIFAR-100 and ImageNet distillation benchmark protocol and use the same teacher–student architectures, pretrained teacher checkpoints, optimizer, learning-rate schedule, batch size, and training length as the public implementations. For reproduced baselines, we use the authors’ released code or configuration without architecture changes. \ours{} uses the same student architecture and training budget as LS-KD; only the distillation objective is changed. Hyperparameters specific to \ours, including loss weights, temperature, augmentation strength, and mixup intervals, are reported in the supplement. For the main results table, we follow the standard approach of reporting mean-of-3 accuracy results.

\subsection{The Preservation and Rescue Decomposition}

We first define an evaluation decomposition used to analyze trained students. Let
\[
\mathcal{D}_{\mathrm{test}} = \{(\mathbf{x}_i, y_i)\}_{i=1}^{N}
\]
be the test distribution, and let \(t\) and \(s\) denote the teacher and student logit functions, respectively. Let \(\mathcal{I}=\{1,\ldots,N\}\) be the set of test indices. The teacher's prediction is correct on the subset
\[
\mathcal{P}
=
\left\{
i \in \mathcal{I} :
\arg\max t(\mathbf{x}_i) = y_i
\right\},
\]
which we call the \textbf{preservation set}. Its complement
\[
\mathcal{R}
=
\mathcal{I} \setminus \mathcal{P}
\]
is the \textbf{rescue set}.
We define the student correctness indicator
\[
c_i(s)
=
\begin{cases}
1, & \arg\max s(\mathbf{x}_i) = y_i,\\
0, & \text{otherwise}.
\end{cases}
\]
Then the student's preservation and rescue accuracy are
\begin{equation}
\mathrm{Pres}(s)
=
\frac{1}{|\mathcal{P}|}
\sum_{i \in \mathcal{P}}
c_i(s),
\tag{1}
\end{equation}
and
\begin{equation}
\mathrm{Rescue}(s)
=
\frac{1}{|\mathcal{R}|}
\sum_{i \in \mathcal{R}}
c_i(s).
\tag{2}
\end{equation}

This decomposition is \textbf{teacher-determined}: the partition of test samples into \(\mathcal{P}\) and \(\mathcal{R}\) depends only on the teacher and the labels, not on the student. Total student accuracy decomposes as
\begin{equation}
\mathrm{Acc}(s)
=
\pi \cdot \mathrm{Pres}(s)
+
(1-\pi) \cdot \mathrm{Rescue}(s),
\qquad
\pi = \frac{|\mathcal{P}|}{N}.
\tag{3}
\end{equation}

\subsection{Results}
\ours's gains are not simply broader teacher imitation. They are concentrated in the errors that standard KD leaves uncorrected, while preservation is maintained rather than traded away. This shows up first at the aggregate level: \ours{} achieves state-of-the-art results on 7 of 9 CIFAR-100 pairs and the second-best performance on ImageNet (Tables~\ref{tab:cifar100} and~\ref{tab:imagenet_cross_arch}), using the same standard KD training regime as LS-KD rather than the more complex sample-relationship modeling used by methods such as VRM~\citep{vrm}.

The preservation-rescue decomposition explains why. As Table~\ref{tab:rescue_comparison} shows, several strong baselines achieve their accuracy gains by driving preservation higher while leaving rescue essentially where LS-KD left it. Most notably CRLD~\citep{crld}, which explicitly incorporates cross-view distillation yet does not improve rescue beyond LS-KD under our decomposition. \ours{}, on the other hand, improves rescue consistently across settings while holding preservation roughly constant. This supports our hypothesis that a fixed-capacity student's accuracy gains need not come from imitating the teacher more faithfully but they can instead come from reallocating capacity toward the errors the teacher already makes. Finally, we show in Table~\ref{tab:teacher-stability} that the gains in rescue are concentrated in samples where the teacher produces different predictions under augmentation.

\begin{table}
\centering
\resizebox{0.5\textwidth}{!}{

\begin{tabular}{lccccc}
\toprule
 & Acc. & Pres. & Rescue & $\Delta$ Pres. & $\Delta$ Rescue \\
\midrule
KD LS & 76.57 & 88.94 & 28.81 & -- & -- \\
\toprule
\textit{View axes:} \\
+ matched augmented & 78.18 & 91.20 & 27.94 & +2.26 & -0.87 \\
+ anchored augmented &77.98 & 90.24 &30.66 & +1.3 & \textbf{+1.85}\\
+ matched interpolated & 77.78 & 90.94 & 26.99 & +2.0 & -1.82\\
+ anchored interpolated & 76.75 & 89.24 & 28.55 & +0.3 &  -0.26\\
+ all cells & 79.05 & 91.50 & 31.02 & +2.56 & +2.21 \\
\midrule
\textit{Directionality:} \\
Reversed, \(s(\mathbf{x}) \rightarrow t(\tilde{\mathbf{x}})\)
& 76.93 & 89.80 & 27.26 & +0.86 & -1.55 \\

Anchored, \(s(\tilde{\mathbf{x}}) \rightarrow t(\mathbf{x})\)
& 77.98 
& 90.24 
& 30.66 &+1.3 &+1.85 \\

\midrule
\textit{CE Supervision:} \\
all cells & 79.05 & 91.50 & 31.02 & +2.56 & +2.21 \\
+ w.o. CE & 78.70 & 91.10 & 30.86 & +2.16 & +2.05 \\ \\
\end{tabular}
}

\caption{
Effect of matched and mismatched views on preservation and rescue.
Mismatched views improve rescue more than matched-view augmentation, showing that the gain is not due only to adding harder inputs.
}
\label{tab:mismatch_rescue}
\end{table}

\begin{table}[ht]
\centering
\small
\setlength{\tabcolsep}{1.5pt}
\resizebox{0.45\textwidth}{!}{
\begin{tabular}{ll l cccc}
\toprule
\textbf{Method} & \textbf{Teacher} & \textbf{Student}
& \textbf{Acc} & \textbf{Rescue} & \textbf{Pres} & \textbf{$\Delta$R / $\Delta$P} \\
\midrule

\multirow{4}{*}{LS KD}
& WRN-40-2 & ShuffleNetV1 & 76.39 & 30.60 & 91.18 & -- / -- \\
& ResNet32$\times$4 & ResNet8$\times$4 & 76.62 & \underline{28.81} & 88.94 & -- / -- \\
& ResNet32$\times$4 & ShuffleNetV2 & 76.55 & 27.60 & 89.30 & -- / -- \\

\midrule
\multirow{4}{*}{VRM}
& WRN-40-2 & ShuffleNetV1 & 78.30 & 31.67 & \textbf{93.36} & -- / -- \\
& ResNet32$\times$4 & ResNet8$\times$4 & 78.76 & 28.33 & \textbf{91.87} & -- / -- \\
& ResNet32$\times$4 & ShuffleNetV2 & 79.18 & 29.64 & \underline{92.02} & -- / -- \\

\midrule
\multirow{4}{*}{CRLD}
& WRN-40-2 & ShuffleNetV1 & 78.41  & \underline{34.09} & 92.72  & -- / -- \\
& ResNet32$\times$4 & ResNet8$\times$4 &  77.36 & 28.60 & 89.99   & -- / -- \\
& ResNet32$\times$4 & ShuffleNetV2 &  78.97 & \underline{30.30}  & 91.58  & -- / -- \\

\midrule
\multirow{4}{*}{\ours{}}
& WRN-40-2 & ShuffleNetV1 & \textbf{78.91} & \textbf{34.73} & \underline{93.17} & \textbf{+0.64} / -0.19 \\
& ResNet32$\times$4 & ResNet8$\times$4 & \textbf{79.06} & \textbf{31.02} & \underline{91.50} & \textbf{+2.21} / -0.37 \\
& ResNet32$\times$4 & ShuffleNetV2 & \textbf{79.95} & \textbf{32.60} & \textbf{92.22} & \textbf{+2.30} / +0.20 \\

\bottomrule
\end{tabular}
}
\caption{
Rescue-preservation decomposition of distillation performance.
\ours{} consistently improves rescue over the strongest rescue baseline, with little average change in preservation.
$\Delta$ values are computed against the best alternative baseline for each benchmark.
}
\label{tab:rescue_comparison}
\end{table}

\definecolor{lightgray}{gray}{0.94}

\begin{table*}[t]
\centering
\small
\setlength{\tabcolsep}{4pt}
\renewcommand{\arraystretch}{1.12}

\resizebox{\textwidth}{!}{%
\begin{tabular}{lccccccccc}
\toprule

\multirow{2}{*}{\textbf{Method}}
& \multicolumn{5}{c}{\textbf{Same-architecture}}
& \multicolumn{4}{c}{\textbf{Cross-architecture}} \\

\cmidrule(lr){2-6}
\cmidrule(lr){7-10}

& R56/R20
& R32$\times$4/R8$\times$4
& WRN40-2/WRN16-2
& WRN40-2/WRN40-1
& VGG13/VGG8
& R32$\times$4/SV2
& VGG13/MV2
& R50/MV2
& WRN40-2/SV1 \\

\midrule

Teacher
& 72.34 & 79.42 & 75.61 & 75.61 & 74.64
& 79.42 & 74.64 & 79.34 & 75.61 \\

Student
& 69.06 & 72.50 & 73.26 & 71.98 & 70.36
& 71.82 & 64.60 & 64.60 & 70.50 \\

\midrule

\multicolumn{10}{c}{\textbf{Feature-based Distillation}} \\
\midrule

FitNets~\cite{fitnets}
& 69.21 & 73.50 & 73.58 & 72.24 & 71.02
& 73.54 & 64.16 & 63.16 & 73.73 \\

AT~\cite{at}
& 70.55 & 73.44 & 74.08 & 72.77 & 71.43
& 72.73 & 59.40 & 58.58 & 73.32 \\

CRD~\cite{crd}
& 71.16 & 75.51 & 75.48 & 74.14 & 73.94
& 75.65 & 69.63 & 69.11 & 76.05 \\

SRRL~\cite{srrl}
& 71.13 & 75.33 & 75.59 & 74.18 & 73.44
& -- & -- & -- & -- \\

PEFD~\cite{pefd}
& 70.07 & 76.08 & 76.02 & 74.92 & 74.35
& -- & -- & -- & -- \\

TaT~\cite{tat}
& 71.59 & 75.89 & 76.06 & 74.97 & 74.39
& -- & -- & -- & -- \\

ReviewKD~\cite{reviewkd}
& 71.89 & 75.63 & 76.12 & 75.09 & 74.84
& 77.78 & 70.37 & 69.89 & 77.14 \\

NORM~\cite{norm}
& 71.35 & 76.49 & 75.65 & 74.82 & 73.95
& 78.32 & 69.38 & 71.17 & 77.63 \\

FCFD~\cite{fcfd}
& 71.96 & 76.62 & 76.43 & 75.46 & 75.22
& 78.18 & 70.65 & 71.00 & 77.99 \\

\midrule

\multicolumn{10}{c}{\textbf{Relation-based Distillation}} \\
\midrule

RKD~\cite{rkd}
& 69.61 & 71.90 & 73.35 & 72.22 & 71.48
& 73.21 & 64.52 & 64.43 & 72.21 \\

CC~\cite{cckd}
& 69.63 & 72.97 & 73.56 & 72.21 & 70.71
& 71.29 & 64.86 & 65.43 & 71.38 \\

SP~\cite{spkd}
& 69.67 & 72.94 & 73.83 & 72.43 & 72.68
& 74.56 & 66.30 & 68.08 & 74.52 \\

ICKD~\cite{ickd}
& 71.76 & 75.25 & 75.64 & 74.33 & 73.42
& -- & -- & -- & -- \\

DIST~\cite{dist}
& 71.75 & 76.31 & -- & 74.73 & --
& 77.35 & 68.50 & 68.66 & 76.40 \\

VRM~\cite{vrm}
& 72.09 & \underline{78.76} & \textbf{77.47} & \textbf{76.46} & \underline{76.19}
& \underline{79.34} & \underline{71.66} & \underline{72.30} & \underline{78.62} \\

\midrule

\multicolumn{10}{c}{\textbf{Logit-based Distillation}} \\
\midrule

KD~\cite{kd}
& 70.66 & 73.33 & 74.92 & 73.54 & 72.98
& 74.45 & 67.37 & 67.35 & 74.83 \\

TAKD~\cite{takd}
& 70.83 & 73.81 & 75.12 & 73.78 & 73.23
& 74.82 & 67.91 & 68.02 & 75.34 \\

CTKD~\cite{ctkd}
& 71.19 & 73.79 & 75.45 & 73.93 & 73.52
& 75.31 & 68.46 & 68.47 & 75.78 \\

NKD~\cite{nkd}
& 70.40 & 76.35 & 75.24 & 74.07 & 74.86
& 76.26 & 70.22 & 70.76 & 75.96 \\

DKD~\cite{dkd}
& 71.97 & 76.32 & 76.24 & 74.81 & 74.68
& 77.07 & 69.71 & 70.35 & 76.70 \\

LSKD~\cite{lskd}
& 71.43 & 76.62 & 76.11 & 74.37 & 74.36
& 75.56 & 68.61 & 69.02 & -- \\

TTM~\cite{ttm}
& 71.83 & 76.17 & 76.23 & 74.32 & 74.33
& 76.55 & 69.16 & 69.59 & 75.42 \\

CRLD~\cite{crld}
& \underline{72.10} & 77.60 & 76.45 & 75.58 & 75.27
& 78.27 & 70.39 & 71.36 & -- \\

\textbf{\ours{}}
& \textbf{72.21} & \textbf{79.33} & \underline{77.10} & \underline{75.95} & \textbf{76.25}
& \textbf{79.95} & \textbf{71.94} & \textbf{72.42} & \textbf{78.91} \\

\bottomrule
\end{tabular}%
}

\vspace{1mm}

\caption{
Top-1 accuracy (\%) on CIFAR-100 for same-architecture and cross-architecture distillation settings.
Best results are shown in bold and second-best results are underlined.
}

\label{tab:cifar100}

\vspace{-2mm}
\end{table*}

\subsection{Ablation Studies}

Our ablations test whether the rescue gain comes from directional anchoring
specifically, rather than from presenting the student a harder input, or
from cross-view mismatch in general. Starting from base logit-standardized
KD, we add each branch individually to isolate its effect
(Table~\ref{tab:mismatch_rescue}).

Difficulty alone does not explain the gain. Matched-view augmentation,
where both student and teacher see the same augmented image, raises
preservation ($+2.26$) but leaves rescue flat or negative ($-0.87$), even
though the student's input is exactly as hard as in the anchored case.
The mismatched augmented branch, using the identical input but a
clean-view teacher target, instead improves rescue ($+1.85$). Since both
branches present the student the same difficult view, the difference must
come from which view supplies the teacher's target, not from input
difficulty.

\begin{figure}
\centering
\includegraphics[width=\linewidth]{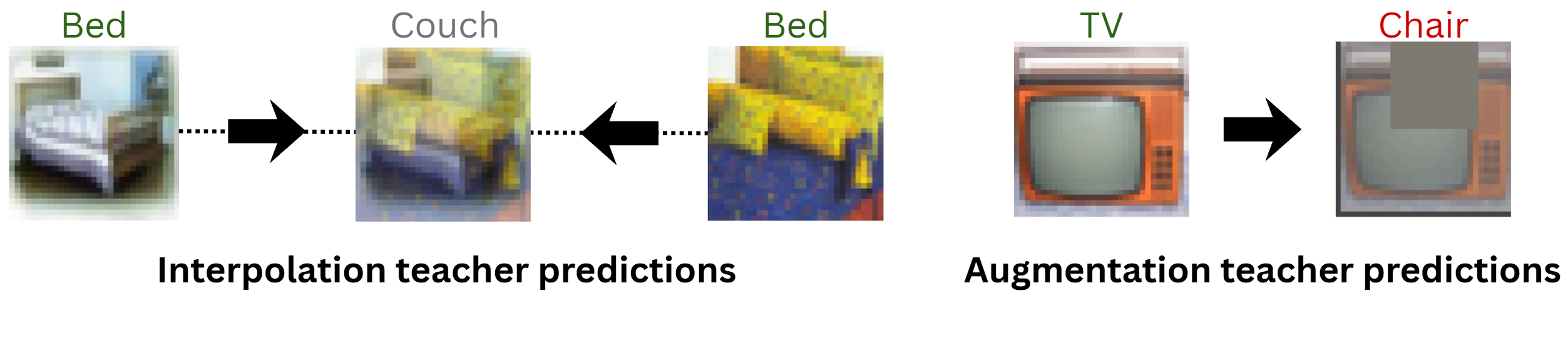}
\caption{Interpolation-based teacher errors remain semantically plausible due to mixed visual content, whereas strong augmentations may distort teacher predictions and benefit from clean-view anchoring.
 }
\label{fig:errz}
\end{figure}

The gain is also specific to augmentation rather than mismatch in
general. The mismatched interpolated branch is structurally identical in
its anchored role, yet produces almost no rescue gain ($-0.26$, versus
$+1.85$ for augmentation). This asymmetry reflects what each transformation
does to the image. Augmentation typically preserves object identity while
degrading teacher reliability, making a clean-view target a meaningful
correction (Figure~\ref{fig:errz}); interpolation can shift semantic
content itself, so the clean-view target is not obviously more correct
than the mixed-view prediction. We return to this distinction in
Section~\ref{sec:discussion}.

Finally, we test whether direction, not mismatch alone, drives the rescue
gain. We compare our anchored direction, $s(\tilde{\mathbf{x}}) \rightarrow
t(\mathbf{x})$, against the reverse, $s(\mathbf{x}) \rightarrow
t(\tilde{\mathbf{x}})$, holding the same views and the same
student-teacher pair fixed. Table~\ref{tab:mismatch_rescue} shows direction is
what matters and reversing it eliminates the rescue gain entirely, falling
slightly below the LS-KD baseline ($27.26$ vs.\ $28.81$). This confirms
that the benefit is not a property of view mismatch itself, but of
assigning the harder view to the student and the more reliable view to
the teacher target. We also report results with and without CE to highlight that those rescue gains are not mainly attributable to ground truth correction.

\begin{table}[t]
\centering
\small

\footnotesize
\setlength{\tabcolsep}{3pt}
\renewcommand{\arraystretch}{0.92}

\begin{tabular}{lcccc}
\toprule
\multirow{2}{*}{Method}
& \multicolumn{2}{c}{R50 $\rightarrow$ MV1}
& \multicolumn{2}{c}{R34 $\rightarrow$ R18} \\
\cmidrule(lr){2-3}
\cmidrule(lr){4-5}
& T1 & T5 & T1 & T5 \\
\midrule

Teacher        & 76.16 & 92.86 & 73.31 & 91.42 \\
Student        & 68.87 & 88.76 & 69.75 & 89.07 \\

\midrule
\multicolumn{5}{c}{\textit{Feature-based}} \\
\midrule

AT~\cite{at}                & 69.56 & 89.33 & 70.69 & 90.01 \\
CRD~\cite{crd}              & 71.37 & 90.41 & 71.17 & 90.13 \\
ReviewKD~\cite{reviewkd}    & 72.56 & 91.00 & 71.61 & 90.51 \\
SRRL~\cite{srrl}            & 72.49 & 90.92 & 71.73 & 90.60 \\
PEFD~\cite{pefd}            & 73.16 & 91.24 & 71.94 & 90.68 \\
FCFD~\cite{fcfd}            & 73.37 & 91.35 & 72.24 & 90.74 \\

\midrule
\multicolumn{5}{c}{\textit{Relation-based}} \\
\midrule

RKD~\cite{rkd}              & 71.32 & 90.62 & 71.34 & 90.37 \\
DIST~\cite{dist}            & 73.24 & 91.12 & 72.07 & 90.42 \\
VRM~\citep{vrm}                          & \textbf{74.16} & 91.78 & \textbf{72.67} & 90.68 \\

\midrule
\multicolumn{5}{c}{\textit{Logit-based}} \\
\midrule

KD~\cite{kd}                & 68.58 & 88.98 & 70.66 & 89.88 \\
TAKD~\cite{takd}            & 70.82 & 90.01 & 70.78 & 90.16 \\
DKD~\cite{dkd}              & 72.05 & 91.05 & 71.70 & 90.41 \\
LSKD~\cite{lskd}            & 73.22 & 91.59 & 72.08 & 90.74 \\
CRLD~\cite{crld}            & 73.53 & 91.43 & 72.37 & 90.76 \\

\midrule
\textbf{\ours{}}                & \underline{73.83} & 91.48 & \underline{72.48} & 90.75 \\
\bottomrule
\end{tabular}

\caption{Top-1 / Top-5 accuracy (\%) on ImageNet. Best results are in bold, while the second best is underlines.}
\label{tab:imagenet_cross_arch}

\end{table}

\begin{table}[t]
\centering
\small
\setlength{\tabcolsep}{3pt}

\begin{tabular}{@{}lrrr@{}}
\toprule
Teacher under aug.& CRLD & Ours & $\Delta$  \\
\midrule
Same answer, all views    & 88.9 & 90.3 & +1.4 \\
Differs on $\ge$1 view    & 47.1 & \textbf{49.7} & \textbf{+2.6} \\
\bottomrule
\end{tabular}
\caption{%
Student accuracy on CIFAR-100 test samples split by teacher prediction stability under augmentation. \ours's gain over CRLD is nearly twice as large on images where the teacher's top-1 class changes across views (+2.6) than on images where it stays fixed (+1.4), consistent with anchored supervision correcting unstable teacher targets.}
\label{tab:teacher-stability}
\end{table}

\subsection{Discussion}
\label{sec:discussion}

The central finding is that the rescue gain is a property of the direction of view asymmetry, not of view mismatch, input difficulty, or generic regularization. Three experiments support this finding. First, matched-view augmentation gives the student an equally hard input yet leaves rescue flat. Second, mismatched interpolation supplies the same anchored structure yet produces almost no rescue. Finally, reversing the anchored direction eliminates the gain entirely. In every case, the views and the student-teacher pair are held fixed and only the assignment of the harder view to the student and the cleaner view to the teacher changes. Directional anchoring is therefore the active ingredient, and the preservation-rescue decomposition is the lens that makes this visible. It separates the gain in teacher-error recovery from the gains in teacher-correct imitation that dominate aggregate accuracy and obscure this distinction. \newline
Through this lens, the matched-versus-anchored distinction becomes more interpretable. Matched-view terms ask the student to reproduce the teacher's behavior on the same observation, which tends to improve preservation but can also reinforce the teacher's responses on difficult or transformed inputs. Anchored terms instead decouple the student input from the teacher target. The student is challenged on a perturbed view while the target is computed from a cleaner, more stable view. \newline 
The same lens also separates \ours{} from prior cross-view distillation. CRLD includes a cross-view term that resembles anchored augmentation, matching the student on a strong view to a teacher on a weak view, but applies it symmetrically alongside the reverse direction and matched-view terms on both sides. Under the decomposition this distinction becomes empirical. CRLD improves aggregate accuracy and preservation yet does not improve rescue beyond LS-KD, whereas \ours's directional design produces larger rescue gains while maintaining preservation. Symmetric cross-view supervision and directional anchoring are thus not interchangeable: the former regularizes, the latter targets error recovery. \newline
Finally, the ablations show that directional anchoring is conditional on what the harder view does to the image. Augmented views typically preserve object identity while degrading teacher reliability, so a clean-view target is a genuine correction. Interpolated views can shift semantic content, so the clean-view target is not obviously more correct than the mixed-view prediction, and anchoring gives little benefit. This is why the final objective combines matched and anchored branches rather than replacing one with the other, and why the design space, rather than a single loss term, is the right level of abstraction. More broadly, while prior work shows that augmentation and sample mixing can improve distillation, the decomposition reveals that they do so through different channels. Augmentation can aid both preservation and rescue, interpolation primarily aids preservation, and the direction of view assignment governs which channel is engaged.

\section{Limitations and Future Work}

While \ours{} consistently improves rescue and overall accuracy, it remains subject to several limitations common to knowledge distillation methods. First, the effectiveness of the asymmetric supervision depends on the choice of view strength and training hyperparameters. We observe that optimal settings vary across teacher-student pairs and student capacities. In particular, smaller or thinner students are more sensitive to aggressive augmentations in the anchored branch, suggesting that the difficulty of the student view must be balanced against the student's ability to recover from mismatched supervision. Nonetheless, without any additional tuning, DIAN-KD remains competitive with specialized heterogeneous-KD methods on structurally dissimilar architecture pairs using the same hyperparameters as above. The results are included in the supplementary material.

Second, similar to prior cross-view distillation approaches, \ours{} increases training cost by requiring additional teacher and student forward passes across multiple views. Although this overhead occurs only during training, reducing the computational cost of asymmetric supervision remains an important direction for future work.

Finally, our preservation-rescue decomposition is currently defined through classification correctness, making it most natural for supervised classification settings. Extending this framework to generative settings such as LLM or VLM distillation remains an open problem. Prior work has already explored interpolation and augmentation strategies in language-model distillation, suggesting that view-asymmetric supervision may also be beneficial in these domains. However, evaluating rescue beyond classification will likely require more general notions of teacher failure and student recovery.

\section{Conclusion}
In this paper, we show that standard knowledge distillation couples input difficulty with target reliability. To decouple them, we propose directional anchoring: training the student on a challenging view while anchoring its supervision to the teacher's prediction on a cleaner view. The resulting gain is strictly directional and reversing the view assignment eliminates it. Furthermore, it is specific to augmentation, which perturbs inputs while preserving class identity, rather than interpolation, which can alter semantic content. Under a preservation-rescue decomposition applied for analysis, directional anchoring is the only tested configuration that substantially improves rescue (student accuracy on teacher-error examples) without sacrificing preservation, achieving the best top-1 accuracy on 7 of 9 CIFAR-100 settings and remaining competitive on ImageNet.
More broadly, our results suggest that the question for distillation is not only how well the student imitates the teacher, but which teacher behaviors are preserved and which teacher errors are corrected. We hope the preservation-rescue lens and the view design space encourage more targeted objectives and more fine-grained evaluation in future distillation work.

{
    \small
    \bibliographystyle{ieeenat_fullname}
    \bibliography{main}
}

\end{document}